\documentclass[10pt,twocolumn,letterpaper]{article}
\usepackage[top=0.85in,bottom=0.9in,left=0.72in,right=0.72in,columnsep=0.26in]{geometry}
\usepackage[T1]{fontenc}
\usepackage[utf8]{inputenc}
\usepackage{amsmath,amssymb,amsthm}
\usepackage{mathptmx}
\DeclareMathAlphabet{\mathcal}{OMS}{cmsy}{m}{n}
\usepackage{booktabs,xcolor,array,enumitem,microtype,dblfloatfix,fancyhdr,titlesec}
\usepackage[font=small,labelfont=bf,skip=5pt]{caption}
\usepackage{graphicx,pgfplots}
\pgfplotsset{compat=1.18}
\usepgfplotslibrary{fillbetween}
\usetikzlibrary{arrows.meta,positioning,decorations.pathreplacing}
\usepackage[numbers,sort&compress]{natbib}
\usepackage[colorlinks=true,allcolors=blue!55!black]{hyperref}
\definecolor{cblue}{HTML}{257DE0}
\definecolor{corange}{HTML}{F47230}
\definecolor{caqua}{HTML}{00B894}
\definecolor{ink2}{HTML}{666666}
\pgfplotsset{paperplot/.style={width=\columnwidth,axis lines=left,axis line style={black!35,-},tick style={black!35},tick align=outside,ymajorgrids,grid style={black!10},tick label style={font=\scriptsize},label style={font=\footnotesize},every axis plot/.append style={no marks}}}
\titleformat{\section}{\large\bfseries}{\thesection}{0.6em}{}
\titleformat{\subsection}{\normalsize\bfseries}{\thesubsection}{0.6em}{}
\titlespacing*{\section}{0pt}{10pt plus 2pt}{4pt}
\titlespacing*{\subsection}{0pt}{8pt plus 2pt}{3pt}
\titlespacing*{\paragraph}{0pt}{5pt plus 1pt}{0.6em}
\setlist{leftmargin=*,itemsep=1pt,topsep=3pt}
\newtheorem{proposition}{Proposition}
\newtheorem{corollary}{Corollary}
\theoremstyle{definition}
\newtheorem{definition}{Definition}
\newcommand{\R}{\mathbb{R}}
\newcommand{\akili}{\textsc{Akili}}
\newcommand{\rem}{\textsc{remembered}}
\newcommand{\fgt}{\textsc{forgotten}}
\newcommand{\nev}{\textsc{never told}}
\newcommand{\rms}{\operatorname{RMSNorm}}

\title{\textbf{Akili: Recognition of Prior Exposure Under\\ Bounded Language Model Memory}}
\hypersetup{pdftitle={Akili: Recognition of Prior Exposure Under Bounded Language Model Memory}}
\hypersetup{pdfauthor={Eden Gilbert Kiseka, John Paul Rugaba, Rogers Mukiibi}}
\author{Eden Gilbert Kiseka\textsuperscript{1}\qquad John Paul Rugaba\textsuperscript{1,2}\qquad Rogers Mukiibi\textsuperscript{2}\\[4pt]
\textsuperscript{1}Sangyin AI\qquad \textsuperscript{2}Victoria University, Kampala\\[3pt]
{\footnotesize\hypersetup{allcolors=black}\href{mailto:edengilbertus@proton.me}{\texttt{edengilbertus@proton.me}}\quad
\href{mailto:johnpaul.rugaba@vu.ac.ug}{\texttt{johnpaul.rugaba@vu.ac.ug}}\quad
\href{mailto:mukiibirogerz@gmail.com}{\texttt{mukiibirogerz@gmail.com}}}}
\date{\vspace{-1.9em}}

\begin{document}
\maketitle

\begin{abstract}
When a language model fails to reproduce a fact, can it tell whether the context ever supplied it? We compare exact recall, answer likelihood and linear probes on paired English passages. After 8{,}000 filler tokens, Mamba-370M recalled $1\%$ of values exactly. On pairs where recall had succeeded nearby and failed at distance, a probe distinguished prior exposure with AUROC 0.956. The true answer's log-probability scored 0.952, leaving open how much the probe relied on residual answer information. A separate experiment with Qwen3.5-0.8B-Base exchanged participants between activities while preserving every word. Probe AUROC fell from 0.9990 with full access to 0.4979 when we blocked direct attention to the facts. Under the same restriction, AUROC was 0.9997 when the presence of an activity alone identified the positive passage. Learned fingerprints also failed to keep misses and false alarms each at or below $10\%$. We derive conditions under which recognizing a past association could reduce retrieval costs and describe \akili, a proposed architecture for making that decision.
\end{abstract}
\section{Introduction}
Suppose a user asks for a colleague's name. If the name appeared earlier, a model that cannot recall it can search the conversation. If the user never supplied it, the same search costs time and may return the name of a different colleague. How much information must the model retain to choose between these actions?

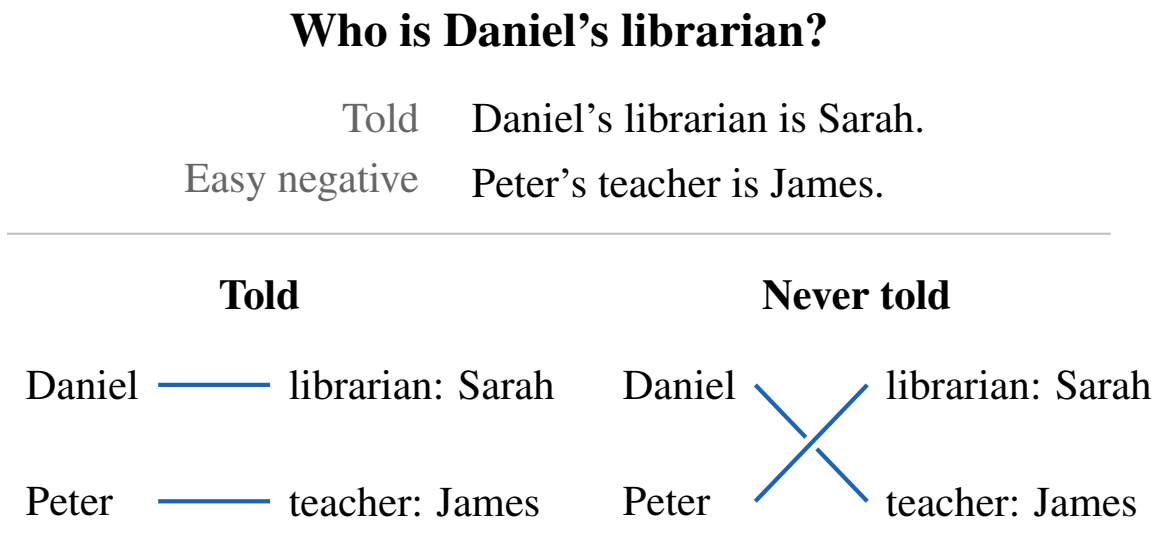
\begin{figure}[htbp]
\centering
\begin{tikzpicture}[font=\footnotesize]
  \node[font=\small\bfseries] at (3.65,.7) {Who is Daniel's librarian?};
  \node[anchor=east,text=ink2] at (2.85,.12) {Told};
  \node[anchor=west] at (2.95,.12) {Daniel's librarian is Sarah.};
  \node[anchor=east,text=ink2] at (2.85,-.31) {Easy negative};
  \node[anchor=west] at (2.95,-.31) {Peter's teacher is James.};
  \draw[black!25] (0,-.65) -- (7.3,-.65);
  \node[font=\footnotesize\bfseries] at (1.67,-1.05) {Told};
  \node[font=\footnotesize\bfseries] at (5.62,-1.05) {Never told};
  \foreach \x in {0,3.95}{
    \node[anchor=west] at (\x,-1.65) {Daniel};
    \node[anchor=west] at (\x,-2.42) {Peter};
    \node[anchor=west,align=left] at (\x+1.74,-1.65) {librarian: Sarah};
    \node[anchor=west,align=left] at (\x+1.74,-2.42) {teacher: James};
  }
  \draw[thick,cblue!80!black] (1,-1.65) -- (1.74,-1.65) (1,-2.42) -- (1.74,-2.42);
  \draw[thick,cblue!80!black] (4.95,-1.65) -- (5.69,-2.42);
  \draw[thick,cblue!80!black,preaction={draw=white,line width=3pt}] (4.95,-2.42) -- (5.69,-1.65);
\end{tikzpicture}
\caption{Person--relation binding, illustrated. In the easy pair the name Daniel alone identifies the told passage. In the lower pair both passages contain both people, roles and values. Only the links change.}
\label{fig:binding-test}
\end{figure}

The question turns on what counts as exposure. A passage may mention both Daniel and a librarian without identifying Daniel's librarian (Figure~\ref{fig:binding-test}). Even a model that reliably detects both terms can fail when the answer depends on who was associated with whom. This distinction resembles the separation of familiarity and recollection in human memory \citep{yonelinas}. We use it to design experimental controls without assuming a shared mechanism.

We first ask what an existing model retains when its exact answer changes with distance. We then test an explicit index of past associations. Finally, we hold the words fixed and vary access to the original evidence. These experiments distinguish three quantities: the ability to rank matched passages, the error rates at a fixed decision threshold and the cost of acting on that decision.

\section{Related work}
Recurrent models such as Mamba \citep{mamba} carry a bounded state across tokens. Hybrid models such as Qwen3.5 \citep{qwen35} also give selected layers direct access to earlier tokens. Methods that gate access to history estimate when retrieval will improve prediction \citep{aha,logo,oda}. Compression-aware abstention asks whether evidence remains available after compression \citep{caa}. We ask whether a model can identify an association it previously encountered after exact recall fails.

\paragraph{Familiar terms and their associations.} In human memory, familiar question terms can influence judgments of knowing \citep{reder92}, and identifying the source of a memory requires additional evidence \citep{source93}. These distinctions motivate controls here without implying a shared cognitive mechanism. \citet{fengbinding} studied how language models bind entities to attributes. Most directly, \citet{afendulev26} isolated attention and recurrence in Qwen3.5 and Falcon-H1 and found that recurrent-only generation could accept unseen compounds made of familiar parts. We extend this comparison to participant--activity assignments and measure exposure, exact recall and answer likelihood on the same pairs. Related deletion experiments show that masked attention can suppress exact answers while candidate scores still reveal past exposure \citep{omission26}.

\paragraph{Agent memory.} LongMemEval includes abstention when requested information is missing \citep{longmemeval}. Other studies examine versioned evidence \citep{discern}, deliberate deletion \citep{bemula} and monitoring an external store through value-free attribute summaries \citep{store26}. The latter already separates access to attribute names from access to their values. We examine whether a specific person--relation pair can be recognized under a restricted memory budget and what errors would make such a check too costly.

\section{Problem formulation}
\label{sec:problem}

A model reads a stream $x_{1:t}$ and maintains a \emph{working memory} $M_t$ of bounded size. The stream contains \emph{facts}, each a pair $(a,v)$ of an \emph{address} and a \emph{value}. In ``my sister is called Amina'', the address is the name of the user's sister and the value is ``Amina''. Let $\mathcal{A}_t$ be the set of addresses that have appeared up to time $t$. The full history is also kept in a \emph{history store} that is slower to access than $M_t$.

\begin{definition}[Behavioral memory states]
Let $E_t(a)=\mathbf{1}\{a\in\mathcal A_t\}$ indicate whether the context supplied the requested fact. For $E_t(a)=1$, let $v_t(a)$ be its latest valid value and define recall without lookup by
\[
 R_t(a)=\mathbf{1}\{\hat v(M_t,a)=v_t(a)\},
\]
where $\hat v$ uses a fixed decoding rule. The awareness test requires exact token agreement. The state is
\begin{itemize}[itemsep=1pt,topsep=2pt]
  \item \rem{} if $E_t(a)=1$ and $R_t(a)=1$;
  \item \fgt{} if $E_t(a)=1$ and $R_t(a)=0$;
  \item \nev{} if $E_t(a)=0$, even if the model guesses the answer. Recall is undefined in this case.
\end{itemize}
\end{definition}

The experimenter knows exposure from the constructed context. The judge must estimate it from memory (Table~\ref{tab:states}). For the judge, \fgt{} covers any failed recall of a supplied value. To study a \emph{loss} of recall with distance, we also require the same model to have reproduced that value nearby. Even this change in behavior leaves open how much information about the value remains.

\paragraph{Testing for residual value information.}
Suppose the context names the user's sister but the model cannot reproduce her name. Can a decoder still distinguish Amina from Sarah? In a proposed test, we randomly assign one of two equally likely names to the same address, holding the rest of the context fixed. We keep both versions together only when both succeed nearby and fail at the test distance. Let $B$ index the assigned value, $H$ be the state before the answer, and $g$ a fixed decoder trained on separate examples. On these balanced pairs its advantage is
\[
 D_g=\Pr\{g(H,a,v_0,v_1)=B\}-\tfrac12 .
\]
Here $(v_0,v_1)$ are the candidates in random order and $B$ indexes the supplied value in that order. A positive population advantage indicates that the decoder can recover some information about which value appeared. A probe that detects whether the address appeared answers a different question.

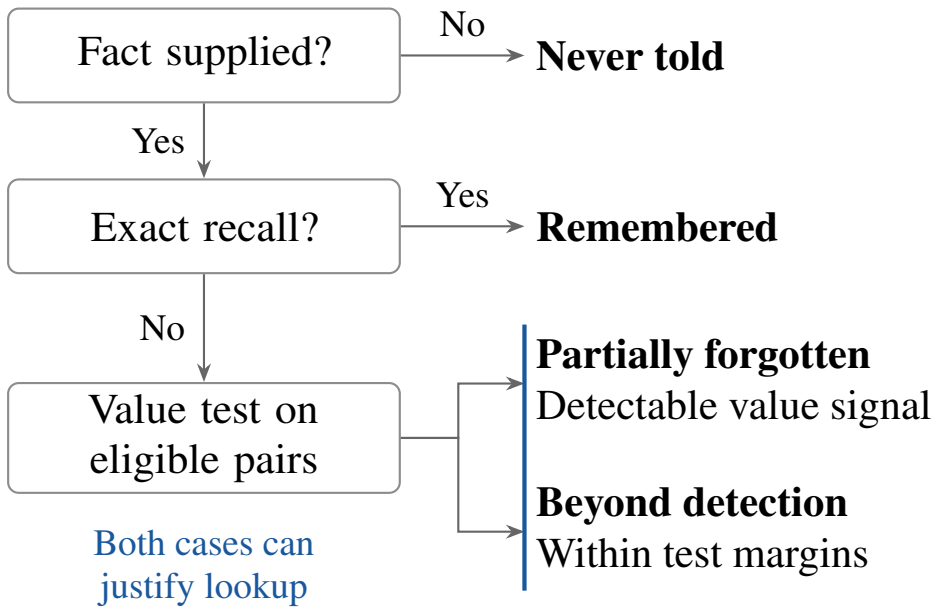
\begin{figure}[htbp]
\centering
\begin{tikzpicture}[font=\footnotesize,
  flow/.style={-{Stealth[length=3.5pt]},draw=ink2},
  test/.style={draw=black!45,rounded corners=2pt,align=center,
    text width=2.45cm,minimum height=.62cm,inner sep=2pt},
  result/.style={align=left,anchor=west,inner sep=2pt,font=\footnotesize}]
  \node[test] (e) at (0,0) {Fact supplied?};
  \node[test] (r) at (0,-1.13) {Exact recall?};
  \node[test] (d) at (0,-2.53) {Value test on\\eligible pairs};
  \node[result] (n) at (2.12,0) {\textbf{Never told}};
  \node[result] (s) at (2.12,-1.13) {\textbf{Remembered}};
  \node[result] (p) at (2.12,-2.17) {\textbf{Partially forgotten}\\Detectable value signal};
  \node[result] (u) at (2.12,-3.15) {\textbf{Beyond detection}\\Within test margins};
  \draw[flow] (e) -- node[above,font=\scriptsize]{No} (n.west);
  \draw[flow] (e) -- node[left,font=\scriptsize]{Yes} (r);
  \draw[flow] (r) -- node[above,font=\scriptsize]{Yes} (s.west);
  \draw[flow] (r) -- node[left,font=\scriptsize]{No} (d);
  \draw[flow] (d.east) -- ++(.38,0) |- (p.west);
  \draw[flow] (d.east) -- ++(.38,0) |- (u.west);
  \draw[cblue!70!black,thick] (2.12,-1.78) -- (2.12,-3.54);
  \node[align=center,font=\scriptsize,text=cblue!70!black] at (0,-3.39) {Both cases can\\justify lookup};
\end{tikzpicture}
\caption{Exposure and recall determine the three action labels. The proposed value test subdivides recall failures after nearby success. Inconclusive tests leave the subdivision open. The judge can request lookup in either case.}
\label{fig:recall-cases}
\end{figure}

Figure~\ref{fig:recall-cases} separates four cases. The distinction between partial forgetting and forgetting beyond detection applies to groups of matched examples. We leave it unresolved when intervals are too wide or the tests disagree. Even a precise result near chance bounds only the tested decoders.

\begin{table}[t]
\centering\footnotesize\setlength{\tabcolsep}{4pt}
\caption{The three memory states and their actions. The last row is not a state but a warning: the model is ready to answer about something it does not recognize.}
\label{tab:states}
\begin{tabular}{llll}
\toprule
Recognized? & Recallable? & State & Action \\
\midrule
Yes & Yes & \rem & Answer \\
Yes & No & \fgt & Look back, then answer \\
No & No & \nev & Say it was not given \\
No & Yes & \emph{Conflict} & Verify first \\
\bottomrule
\end{tabular}
\end{table}

\section{Recognition after a loss of exact recall}
\label{sec:awareresults}
We created pairs of passages that share the question, answer prefix and unrelated filler. Each passage contains four invented facts. In the negative passage we replace the queried fact. We count a pair as eligible if the model reproduced the supplied value exactly with no filler and failed at the tested distance. Thus recall rates describe all positive passages, while probe scores describe a selected subset. AUROC measures how often a random positive scores above a random negative, counting ties as half.

As a control, we cyclically shifted the fact passages by one item within each condition, keeping the filler and question fixed. This breaks the link between the question and the facts while preserving the question itself.
\subsection{Restricted attention in Qwen}

\paragraph{Setup.} We limited each softmax attention layer in Qwen3.5-0.8B-Base to the current token and 127 preceding tokens. Each context holds four invented facts followed by unrelated text. In the never-told version, one fact is replaced. Linear probes were trained on 1{,}800 pairs, their layer and penalty were chosen on 600 pairs, and they were tested on 1{,}200 pairs about school and money, which are topics the probes never saw. The test pairs are built from 24 types of fact, 12 per topic, and all intervals resample these 24 types.

\begin{figure*}[t]
\centering
\begin{minipage}[t]{.48\textwidth}
\centering
{\small\bfseries (a) A path through three attention windows}\par\medskip
\begin{tikzpicture}[x=1.55cm,y=.68cm,font=\footnotesize]
  \foreach \x/\pos in {0/1,1/128,2/255,3/382}{
    \draw[black!20,dashed] (\x,0) -- (\x,3.32);
    \node[below=3pt] at (\x,0) {\pos};
  }
  \node[anchor=east,text=ink2] at (-.23,-.36) {Token};
  \foreach \y/\layer in {0/Input,1/Layer 4,2/Layer 8,3/Layer 12}{
    \node[anchor=east] at (-.23,\y) {\layer};
    \draw[black!15] (0,\y) -- (3,\y);
  }
  \foreach \i in {0,1,2}{
    \draw[cblue!18,line width=7pt] (\i,\i+1) -- (\i+1,\i+1);
    \draw[cblue!75!black,thick,-{Stealth[length=4pt]},shorten >=3pt]
      (\i,\i) -- node[midway,fill=white,inner sep=1pt,font=\scriptsize] {$+127$} (\i+1,\i+1);
  }
  \foreach \i in {0,1,2,3} \fill[cblue!70!black] (\i,\i) circle (2.2pt);
\end{tikzpicture}
\end{minipage}\hfill
\begin{minipage}[t]{.51\textwidth}
\centering
{\small\bfseries (b) Local reach compared with filler length}\par\medskip
\begin{tikzpicture}[x=.00255cm,y=.68cm,font=\footnotesize]
  \foreach \y/\name/\reach in {2.1/Probe (layer 12)/408,.85/Output (layer 24)/816}{
    \node[anchor=east] at (-30,\y) {\name};
    \fill[cblue!20] (0,\y-.23) rectangle (\reach,\y+.23);
    \draw[cblue!75!black,thick] (0,\y) -- (\reach,\y);
    \draw[cblue!75!black,thick] (\reach,\y-.23) -- (\reach,\y+.23);
  }
  \foreach \x/\gap in {150/150,500/500,2000/{2{,}000}}{
    \draw[corange!80!black,densely dashed] (\x,0) -- (\x,2.78);
    \node[above,text=corange!65!black] at (\x,2.78) {\gap};
  }
  \node[anchor=east] at (-30,3.05) {Filler tokens};
  \draw[black!50] (0,0) -- (2000,0);
  \foreach \x in {0,408,816,2000}{
    \draw[black!50] (\x,0) -- (\x,-.1);
    \node[below=2pt] at (\x,0) {\pgfmathprintnumber[1000 sep={,}]{\x}};
  }
  \node[anchor=east,text=ink2] at (-30,-.36) {Tokens back};
\end{tikzpicture}
\end{minipage}
\caption{Local information paths in Qwen3.5-0.8B-Base. (a) Each shaded window includes the current position. Arrows show one possible relay, omitting intervening position-preserving steps. (b) Bars include local convolutions and measure distance back from the current token, so a span of 409 positions reaches 408 tokens back. Dashed lines mark filler lengths alone; question tokens add to the distance. A gap beyond a bar rules out a purely local path at that layer.}
\label{fig:local-reach}
\end{figure*}
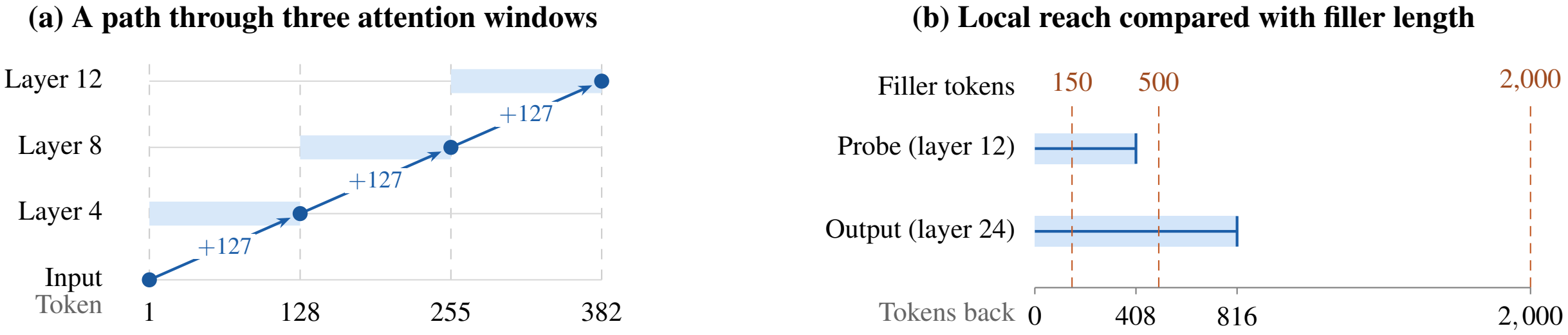

\paragraph{How far can local operations reach?} Validation selected layer 12 at all three distances. By that layer, three attention windows can relay information across $1+3(128-1)=382$ token positions, including the current one (Figure~\ref{fig:local-reach}a). The nine causal convolutions of width four add at most $9(4-1)=27$ positions \citep{qwen35}. Thus a path that bypasses recurrent state can span up to 409 positions at the probe and 817 at the final layer. The 150-token gap lies within both bounds. The 500-token gap exceeds the probe's bound only, and the 2{,}000-token gap exceeds both (Figure~\ref{fig:local-reach}b). These bounds describe possible paths. Measuring how much the probe relies on recurrence would require an ablation.

\paragraph{Exact recall and answer likelihood.} Qwen reproduced $97.5\%$ of told values exactly with no filler and none after 150, 500 or 2{,}000 tokens. For the 1{,}170 values it recalled nearby, we scored the true answer in both contexts by averaging the log-probability of each token given the correct preceding tokens. Pooled AUROC compares every told score with every never-told score, usually for different answers. It stayed close to 0.5 at all three distances (0.496, 0.491 and 0.505).

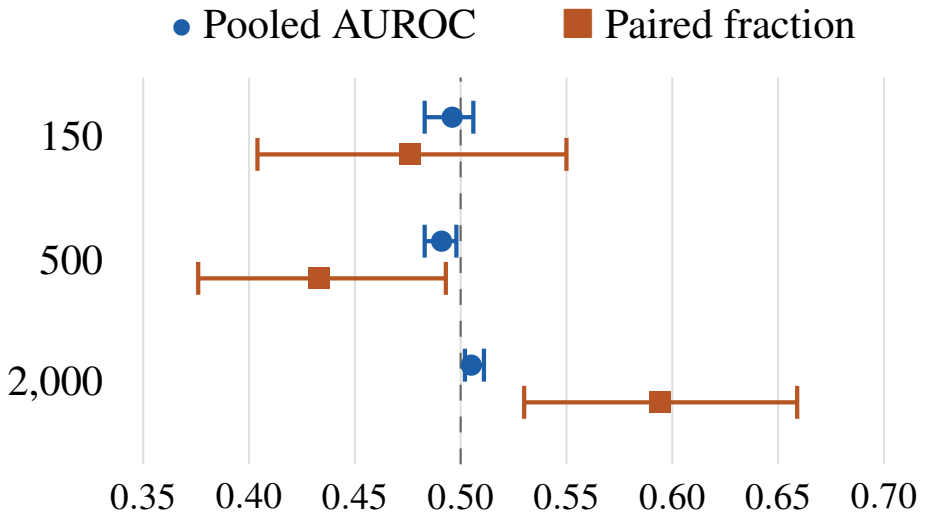
\begin{figure}[htbp]
\centering
\begin{tikzpicture}[x=14cm,y=.82cm,font=\footnotesize]
  \foreach \x in {.35,.40,.45,.50,.55,.60,.65,.70}{
    \draw[black!12] (\x,0) -- (\x,3.12);
    \node[below,font=\scriptsize] at (\x,0) {\pgfmathprintnumber[fixed,precision=2,fixed zerofill]{\x}};
  }
  \draw[ink2,dashed] (.50,0) -- (.50,3.12);
  \foreach \y/\gap/\a/\lo/\hi/\b/\lft/\rgt in {
    2.65/150/.496/.482/.507/.476/.403/.551,
    1.65/500/.491/.482/.499/.433/.375/.494,
    .65/{2{,}000}/.505/.501/.512/.594/.529/.660}{
    \node[anchor=east] at (.34,\y) {\gap};
    \draw[cblue!75!black,thick,|-|] (\lo,\y+.15) -- (\hi,\y+.15);
    \fill[cblue!75!black] (\a,\y+.15) circle[radius=2pt];
    \draw[corange!75!black,thick,|-|] (\lft,\y-.15) -- (\rgt,\y-.15);
    \node[fill=corange!75!black,inner sep=2pt] at (\b,\y-.15) {};
  }
  \node at (.525,3.55) {\textcolor{cblue!75!black}{$\bullet$} Pooled AUROC\qquad
    \textcolor{corange!75!black}{$\blacksquare$} Paired fraction};
\end{tikzpicture}
\caption{Qwen's true-answer scores by filler length (tokens). The paired fraction counts how often the told score is higher within a pair. The dashed line marks 0.5. Bars show 95\% percentile intervals from resampling the 24 relation types with replacement, keeping pairs intact (1{,}000 draws for pooled AUROC; 10{,}000 for paired fractions, seed 42).}
\label{fig:paired-value}
\end{figure}

\paragraph{Comparing the same answer.} In an exploratory analysis, we counted how often the told context gave the true answer a higher score than its matched never-told context (Figure~\ref{fig:paired-value}). With the question and answer fixed, even small differences count, regardless of how likely the answer is in other examples. The told score was higher in 557 of 1{,}170 pairs at 150 tokens ($47.6\%$), 507 at 500 ($43.3\%$) and 695 at 2{,}000 ($59.4\%$). There were no ties. The median difference (told minus never-told) changed from $-0.051$ nats per token at 500 tokens to $+0.041$ at 2{,}000. We do not know why the direction reversed. A higher score within a pair does not imply that Qwen could recover the answer.

\begin{table}[t]
\centering\footnotesize\setlength{\tabcolsep}{4pt}
\caption{Awareness test on held-out topics after exact recall fails (AUROC, 0.5 is chance). The hybrid rows report measured scores. The ideal cutoff row gives the theoretical result for identical retained suffixes with positions reset and no earlier state.}
\label{tab:awareness}
\begin{tabular}{lcccc}
\toprule
Memory type & Same & Reworded & Near miss & Swapped \\
\midrule
Hybrid, 150 tokens & 0.994 & 0.937 & 0.966 & 0.498 \\
Hybrid, 500 tokens & 0.998 & 0.942 & 0.965 & 0.500 \\
Hybrid, 2{,}000 tokens & 0.890 & 0.757 & 0.781 & 0.500 \\
Ideal cutoff & \emph{0.5} & \emph{0.5} & \emph{0.5} & \emph{0.5} \\

\bottomrule
\end{tabular}
\end{table}

\paragraph{Recognition after exact recall failed.} On the same 1{,}170 pairs, the probe distinguished told from never-told contexts with an AUROC of 0.942 at 150 tokens (95\% interval 0.928 to 0.955, resampling relation types) and 0.944 at 500 tokens (0.935 to 0.954). Table~\ref{tab:awareness} gives the parts. The overall score pools three kinds of pair, with the same wording, with rewording, and with a near miss, and is lower than two of the three because their scores lie on somewhat different scales. Near misses scored 0.943 or more for another topic of the same person, and 0.975 or more for the same topic of another person. Giving each question the context of a different item reduced the score to chance. Output confidence scored 0.482 and 0.457 (intervals 0.464 to 0.497, and 0.443 to 0.467): the model was a little less confident after a told fact than after a never-told one. We have not established why.

\paragraph{Recognition at longer distances.} At 2{,}000 tokens the same procedure gave 0.802 (0.778 to 0.828). The trace weakened most where it was already weakest: reworded questions fell to 0.757, and another topic of the same person to 0.712 (0.685 to 0.747), against 0.853 for the same topic of another person. Swapped contexts stayed at chance (0.500), and output confidence was close to chance (0.497). At the validation threshold the probe missed $60\%$ of told facts, with $7.9\%$ false alarms.

\subsection{Recurrent memory in Mamba}

\paragraph{A model without attention.} We repeated the test on Mamba-370M, which carries information across long distances through its recurrent state. With the original items, exact recall was $49\%$ next to the question, $33\%$ after 150 tokens, $28\%$ after 500 and $19\%$ after 2{,}000. On the facts it gave up close but failed to repeat at a distance (217, 286 and 368 test pairs), the probe scored 0.948 (0.933 to 0.965), 0.945 (0.932 to 0.961) and 0.932 (0.915 to 0.952), with swapped contexts at chance. The true value's mean log-probability per token separated told from never-told contexts almost perfectly (AUROC 1.000, 0.999 and 0.996). Its median was $-1.0$ for told facts against $-5.9$ for never-told facts at 150 tokens, and still $-1.3$ against $-5.8$ at 2{,}000.

\paragraph{Mamba at longer distances.} We generated a new set of items with enough filler for 8{,}000 tokens, keeping the same topic splits and probe selection procedure. Mamba recalled $50\%$ of told values exactly with no filler. We tested the same items at both longer distances (Table~\ref{tab:mamba-long}). At 8{,}000 tokens, exact recall fell to $1\%$, yet the probe distinguished told from never-told contexts with an AUROC of 0.956. The true value's log-probability still distinguished the two almost as well (0.952). This diagnostic requires the correct answer, which the probe does not receive.

\begin{table}[htbp]
\centering\footnotesize
\caption{Mamba-370M on the longer run. Exact recall covers all 1{,}200 told contexts. At each distance, we score AUROC only on pairs where Mamba recalled the value nearby and failed at that distance. Brackets give 95\% bootstrap intervals over the 24 test relation types.}
\label{tab:mamba-long}
\setlength{\tabcolsep}{3pt}
\begin{tabular}{lcc}
\toprule
Filler length & 4{,}000 tokens & 8{,}000 tokens \\
\midrule
Exact recall & $18\%$ & $1\%$ \\
Eligible pairs & 405 & 591 \\
Probe AUROC & 0.945 [0.931, 0.958] & 0.956 [0.944, 0.967] \\
Swapped contexts & 0.497 & 0.508 \\
Output confidence & 0.561 & 0.590 \\
True value's log-probability & 0.996 & 0.952 \\
\bottomrule
\end{tabular}
\end{table}

\paragraph{How much of the value remains?} As an exploratory check at each distance, we kept pairs where the true value's mean log-probability per token in the told context was at or below the 95th percentile for eligible never-told test contexts. Only 13 of 871 observations qualified across the three shorter distances. At 4{,}000 tokens only 8 pairs qualified, too few to score. At 8{,}000 tokens the probe scored 0.943 on 111 qualifying pairs. This cutoff allows the told context to give the answer a higher probability than its matched alternative. The probe could still be reading residual information about the value.

\paragraph{Could the probe recognize just the name?}
We reconstructed the 1{,}170 eligible Qwen pairs and searched the four facts for the exact possessive form of the person's name in the question. It occurred in all 1{,}170 told passages and 193 never-told passages. Counting ties as half, this binary rule scores $1-193/(2\times1{,}170)=0.918$ AUROC. The rule reads the original passage directly. Its score measures a shortcut in the data, not what a model can recover from bounded memory.

\begin{table}[htbp]
\centering\footnotesize
\caption{Probe AUROC on near misses, with eligible pair counts in parentheses. The replacement keeps the person and changes the relation, or keeps the relation and changes the person. The last two rows use the separate long run.}
\label{tab:binding-controls}
\setlength{\tabcolsep}{4pt}
\begin{tabular}{lrrr}
\toprule
Model & Tokens & Same person & Same relation \\
\midrule
Qwen & 150 & 0.957 (193) & 0.975 (201) \\
     & 500 & 0.943 (193) & 0.978 (201) \\
     & 2{,}000 & 0.712 (193) & 0.853 (201) \\
\midrule
Mamba & 150 & 0.933 (41) & 0.955 (42) \\
      & 500 & 0.954 (47) & 0.936 (51) \\
      & 2{,}000 & 0.910 (64) & 0.930 (65) \\
\midrule
Mamba & 4{,}000 & 0.944 (62) & 0.918 (78) \\
      & 8{,}000 & 0.928 (106) & 0.953 (119) \\
\bottomrule
\end{tabular}
\end{table}

On same-person pairs the name rule ties every time. Mamba's probe still scored 0.928 on 106 such pairs at 8{,}000 tokens (Table~\ref{tab:binding-controls}). The relation alone could distinguish these contexts. Conversely, the person's name could distinguish same-relation pairs. Success on both subsets still leaves open whether the probe detects which relation belongs to which person.

\paragraph{Length and repetition.} The four-fact passages differed in whitespace-delimited word count in 992 of the 1{,}170 Qwen pairs ($84.8\%$). Word counts do not measure token lengths, but the generator leaves position cues uncontrolled. Both models saw filler drawn from shuffled repetitions of just 40 sentences. Generalization to varied documents and conversations remains untested.

\paragraph{Limits of the test.} At a validation false-alarm rate of $5\%$, the Qwen probe missed $28\%$, $29\%$ and $60\%$ of told facts at the three distances. The attention limit was imposed after training. A preliminary trial exposed scores on some test items before we added secondary measures; the probe and primary measure stayed fixed. The intervals do not adjust for multiple distances. Neither model has undergone a long-distance test with crossed assignments and matched alternative values.

\section{An explicit index of prior exposure}
\label{sec:address}
We propose \akili{} as a way to separate the decision to search from the ability to produce a value. A recurrent state summarizes the stream, a local window retains recent text and a separate index records where a fact appeared. The full history remains available for a slower lookup. The following design motivates the component tests; we have not trained the complete architecture.

\begin{figure*}[t]
\centering
\begin{tikzpicture}[font=\scriptsize,>=Stealth,
 t/.style={draw=ink2,rounded corners=3pt,text width=31mm,align=left,inner sep=4pt,fill=black!3},
 a/.style={draw=corange,fill=corange!16,rounded corners=3pt,align=center,minimum height=8mm,minimum width=15mm}]
\begin{scope}[shift={(6.25,0)}]
\node[anchor=south] at (1.95,.1) {\textbf{Seen-it memory}};
\foreach \r/\pat/\p in {0/{1,0,1,1,0,0,1,0,1,0}/{12},1/{0,1,1,0,1,0,0,1,1,1}/{840},2/{1,1,0,0,0,1,1,0,0,1}/{2,107},3/{0,0,1,1,1,0,1,1,0,0}/{5,390}}{
 \foreach \b [count=\c from 0] in \pat {
  \ifnum\b=1 \ifnum\r=1 \fill[corange](\c*.27,-\r*.5)rectangle++(.24,-.34);\else\fill[ink2!55](\c*.27,-\r*.5)rectangle++(.24,-.34);\fi\fi
  \draw[ink2!45,line width=.3pt](\c*.27,-\r*.5)rectangle++(.24,-.34);}
 \node[anchor=west] at (2.8,-\r*.5-.17) {at \p};}
\node[anchor=north,ink2] at (1.35,-1.95) {fingerprint, 256 bits};\node[anchor=north,ink2] at (3.25,-1.95) {position};
\end{scope}
\node[t,text width=29mm] (w) at (1.1,-.67) {\textbf{Statement}\\ ``My sister is called Amina.''};
\node[a] (aw) at (4.2,-.67) {statement\\ head};
\draw[->](w)--(aw);\draw[->,corange,line width=1pt](aw)--node[above,text=black]{write}(6.2,-.67);
\node[a] (r) at (12.05,-.85) {question\\ head};
\node[t] (q1) at (15.1,-.1) {``What did I say my sibling was called?''\\ 21 bits differ: \textbf{seen}};
\node[t] (q2) at (15.1,-1.7) {``What's my brother's name?''\\ 74 bits differ: \textbf{not seen}};
\draw[->](q1.west)-|(r.north);\draw[->](q2.west)-|(r.south);
\draw[->](r)--node[above]{nearest}(10.3,-.85);
\end{tikzpicture}
\caption{The seen-it memory. A statement adds one fingerprint and its position. A later question is turned into a fingerprint of its own and compared with the list. A reworded question should land close to the original, and a question about something never mentioned should not. Bit patterns and distances are illustrative.}
\label{fig:seenit}
\end{figure*}
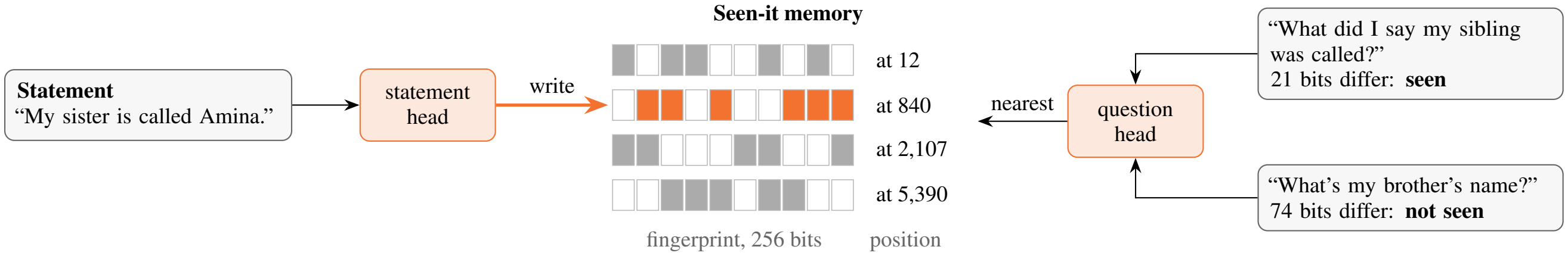

The seen-it memory stores addresses, not values (Figure~\ref{fig:seenit}). At selected positions the model forms an \emph{address vector} from the hidden state $h_t$ after a second pass through the shared layers. Statements and questions are phrased differently, so each has its own small projection head, an asymmetry that has also proved useful for hashing queries and keys in attention \citep{dashkv}:
\begin{equation}
  u_t=\begin{cases}\rms(W_{\mathrm{s}} h_t) & \text{for a statement},\\ \rms(W_{\mathrm{q}} h_t) & \text{for a question}.\end{cases}
\end{equation}

The address of ``my sister is called Amina'' should be close to that of ``what is my sister's name?'' and of ``what did I say my sibling was called?'', and far from that of ``what is my brother's name?''.

\subsection{Writing and reading}

An address is reduced to a \emph{fingerprint} of $L=256$ bits, the signs of a learned projection $W_f\in\R^{L\times d_a}$:
\begin{equation}
  s(u)=\mathbf{1}\!\left[W_f\,u>0\right]\in\{0,1\}^{L}.
\end{equation}

\paragraph{Write.} A write gate $w_t\in\{0,1\}$ fires at positions that complete a fact. It appends the pair $(s(u_t),t)$ to a list $\mathcal{F}$. Entries do not decay, which is the essential difference from the recurrent summary.

\paragraph{Read.} For a question address $u$, the memory returns the distance to the nearest entry and a recognition score,
\begin{equation}
  d(u)=\min_{(s,t)\in\mathcal{F}}\operatorname{Ham}\left(s(u),s\right),\qquad f(u)=1-\frac{d(u)}{L},
  \label{eq:read}
\end{equation}
together with the positions of all entries within a threshold distance $\tau$. Reading precedes writing at each position, so a question cannot recognize itself.

\paragraph{Knowing when recognition is unreliable.} With many entries, a close match may arise by chance. If unrelated fingerprints differed in independent fair bits, the expected number of unrelated entries within distance $d$ would be
\begin{equation}
  \phi=|\mathcal{F}|\;2^{-L}\sum_{i=0}^{d}\binom{L}{i}.
  \label{eq:chance}
\end{equation}
We propose giving $\log\phi$, the \emph{chance level} of the best match, to the judge, so that it can trust recognition less as the list grows.

\paragraph{Choosing an action.} A separate head would estimate recall from the hidden state and recurrent readouts. Its training target is exact agreement with the current context without lookup, defined only on supplied facts. A judge trained on all three states would combine this estimate with recognition, match counts and the estimated dependence of the question on context. When exposure looks likely but recall looks unreliable, the model would reopen the indicated passages before answering. A low recognition score can also reflect a poor address, so a high cost of false denial favors verification.

\section{Testing learned addresses}
\subsection{Reworded questions}

\paragraph{Setup.} We used Qwen3.5-0.8B-Base. Each question is scored against a memory of 20 facts that contains its answer, and against the same memory with that one fact replaced by a near miss: another topic for the same person, or the same topic for another person. The question is identical in both cases, so it carries no cue. All facts are invented and in English. We set the following criterion before any run: with reworded questions, the learned 256-bit fingerprint should miss at most $10\%$ of told facts and raise at most $10\%$ false alarms on both kinds of near miss, with a threshold chosen on validation topics.

\paragraph{Round 1: frozen model.} The base model was frozen, and heads were trained on 28 topics from family and travel. On medical and work topics, the fingerprint missed $71\%$ of told facts with $9\%$ false alarms, for both kinds of near miss. Table~\ref{tab:round1} shows why. Even without hashing, misses were about $77\%$ at a $5\%$ false-alarm rate, so most of the loss lies in the address and not in the bits. The heads fitted their training topics and did not carry over to new ones. The slot table was close to chance, which supports the choice of fingerprints.

\begin{table}[t]
\centering\footnotesize\setlength{\tabcolsep}{4pt}
\caption{Address test, round 1, on topics never seen in training: reworded questions, 20 facts in memory, mean of five seeds. ``Miss'' is the share of told facts missed at $5\%$ false alarms. Untrained states have no seeds.}
\label{tab:round1}
\begin{tabular}{lcccc}
\toprule
 & \multicolumn{2}{c}{Same person} & \multicolumn{2}{c}{Same topic} \\
Method & AUROC & Miss & AUROC & Miss \\
\midrule
Untrained states, cosine & 0.645 & 81.8\% & 0.721 & 76.2\% \\
Trained, cosine & 0.713 & 77.5\% & 0.707 & 76.2\% \\
Fingerprint, 256 bits & 0.697 & 80.6\% & 0.685 & 79.8\% \\
Fingerprint, 128 bits & 0.681 & 84.4\% & 0.665 & 83.4\% \\
Sparse code & 0.613 & 91.3\% & 0.608 & 90.3\% \\
Slot table, $b=9$ & 0.536 & 95.4\% & 0.531 & 95.5\% \\
\bottomrule
\end{tabular}
\end{table}

\paragraph{Round 2: tuning the last six layers.} Round 2 uses 363 training topics, new invented people in every batch, and new test topics (school and money). One arm trains only the heads, and the other also trains the last six layers of the model. The second arm was chosen in advance as the main result. With the threshold fixed on validation topics, its fingerprint missed $19.4\%$ of told facts (95\% interval 12.5 to 26.6, resampling topics) with $17.8\%$ false alarms (15.1 to 20.8) when the near miss was the same person. When it was the same topic, it missed $19.0\%$ (12.0 to 26.4) with $0.1\%$ false alarms. Both conditions exceeded the miss limit.

\begin{figure}[t]
\centering
\includegraphics[width=\linewidth]{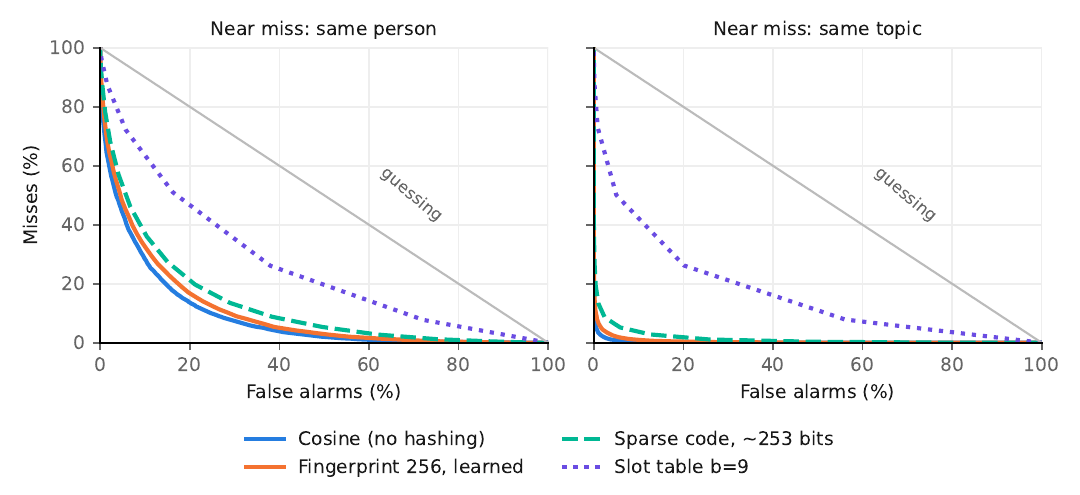}
\caption{Round 2 test results with the last six layers trained. Lower left is better. People are told apart almost perfectly (right). Topics of one person are still confused (left).}
\label{fig:round2}
\end{figure}

Table~\ref{tab:round2} and Figure~\ref{fig:round2} locate the failure. Telling two people apart is nearly solved: at $5\%$ false alarms, $2.3\%$ of facts are missed. Telling two topics of the same person apart is not: $49.5\%$ are missed. Hashing costs some accuracy, but not most of it: without hashing, misses were $43.5\%$ and $0.9\%$. The address is again the weak part, and not the fingerprint. Training the last layers improved every row that the two arms share. With those layers trained, the addresses of the same person and of the same topic were both better separated than by a small general-purpose sentence-embedding model that was not adapted to this task (all-MiniLM-L6-v2 \citep{sbert,minilm}). With the original wording, the fingerprint missed about $1\%$ or less. With 200 facts in memory instead of 20, misses on reworded questions stayed at $49.5\%$ for the same person and rose from $2.3\%$ to $5.7\%$ for the same topic.

\begin{table}[t]
\centering\footnotesize\setlength{\tabcolsep}{4pt}
\caption{Address test, round 2, on topics never seen in training: reworded questions, 20 facts in memory, mean of three seeds. ``Miss'' is the share of told facts missed at $5\%$ false alarms. Untrained states and the sentence embedder (all-MiniLM-L6-v2) have no seeds.}
\label{tab:round2}
\begin{tabular}{lcccc}
\toprule
 & \multicolumn{2}{c}{Same person} & \multicolumn{2}{c}{Same topic} \\
Method & AUROC & Miss & AUROC & Miss \\
\midrule
Untrained states, cosine & 0.651 & 82.3\% & 0.751 & 71.2\% \\
Sentence embedder, cosine & 0.858 & 56.1\% & 0.910 & 42.8\% \\
\midrule
\multicolumn{5}{l}{\emph{Heads only}} \\
Cosine & 0.863 & 61.0\% & 0.946 & 26.0\% \\
Fingerprint, 256 bits & 0.838 & 65.5\% & 0.907 & 40.7\% \\
\midrule
\multicolumn{5}{l}{\emph{Heads and last six layers}} \\
Cosine & 0.912 & 43.5\% & 0.998 & 0.9\% \\
Fingerprint, 256 bits & 0.897 & 49.5\% & 0.995 & 2.3\% \\
Fingerprint, 128 bits & 0.883 & 55.3\% & 0.992 & 4.1\% \\
Sparse code & 0.873 & 57.0\% & 0.986 & 7.4\% \\
Slot table, $b=9$ & 0.735 & 82.3\% & 0.831 & 65.0\% \\
\bottomrule
\end{tabular}
\end{table}

\paragraph{Caveats.} Sentences are encoded one at a time and not inside a long conversation, so the test is closer to a sentence-embedding test than to addressing inside a running model, and questions come from templates. A short trial run printed early scores on the round 2 test topics; no setting was changed in response. This test concerns recognition after rewording. Telling forgotten from never told is the subject of Section~\ref{sec:awareresults}.

\subsection{Round 3: recognition with crossed assignments}
\label{sec:round3}

Can a recognizer tell which person a fact concerns when both people and both relations appear in both passages? We generated 3{,}600 training, 1{,}020 validation and 1{,}800 test pairs. Each pair shared a reworded question and two equally long prompts in Qwen tokens, each with 20 facts in randomized positions. The test set contained 600 pairs per condition. School and money were held out from fitting and calibration but had appeared in Round~2.

In the \emph{same-person} condition, the negative passage changed the relation. In the \emph{same-relation} condition, it changed the person. A name check alone separated all 600 pairs in the latter condition: the queried name appeared only in the positive passage. In the \emph{binding} condition, we exchanged the people in two facts (Figure~\ref{fig:binding-test}). Both passages then contained the same words with the same multiplicities.

\paragraph{Methods.} We froze Qwen3.5-0.8B-Base and trained heads for 1{,}000 steps per seed (0, 1, 2). The joint fingerprint scored each fact by the fraction of 256 bits matching the question. The split fingerprint learned 128 bits each for person and relation and took the lower agreement within each fact. Both retained the maximum over facts. A linear probe read the final prompt state with attention to all 20 facts. The combined score averaged the probe and split scores after standardizing each on training data. The probe therefore had direct access to the passage, whereas the fingerprints compared separately encoded facts. This comparison measures in-context recognition; it neither matches inference cost nor tests forgetting.

\begin{table}[t]
\centering\footnotesize\setlength{\tabcolsep}{3.5pt}
\caption{Round 3, means over three seeds on the same test pairs. Miss and false-alarm (FA) rates use validation cutoffs. Min.\ BE is the exploratory minimum balanced error on the test scores. All columns except AUROC are percentages.}
\label{tab:round3}
\begin{tabular}{lrrrr}
\toprule
Method & AUROC & Miss & FA & Min.\ BE\\
\midrule
\multicolumn{5}{l}{\emph{Same person, different relation}}\\
Joint & 0.722 & 68.39 & 8.28 & 33.28\\
Split & 0.647 & 70.50 & 12.28 & 38.81\\
Probe & 0.903 & 27.39 & 9.72 & 16.39\\
Combined & 0.894 & 25.17 & 12.11 & 16.81\\
\midrule
\multicolumn{5}{l}{\emph{Same relation, different person}}\\
Joint & 0.749 & 67.28 & 5.67 & 31.39\\
Split & 0.790 & 70.72 & 2.89 & 28.00\\
Probe & 0.963 & 28.50 & 0.56 & 9.22\\
Combined & 0.975 & 24.56 & 1.22 & 7.42\\
\midrule
\multicolumn{5}{l}{\emph{Crossed binding}}\\
Joint & 0.685 & 68.17 & 10.33 & 36.14\\
Split & 0.672 & 70.44 & 9.28 & 37.03\\
Probe & 0.864 & 25.94 & 16.72 & 20.28\\
Combined & 0.874 & 21.72 & 19.61 & 20.11\\
\bottomrule
\end{tabular}
\end{table}

\paragraph{Decision rule.} For each method and seed we set one cutoff just above the 35th highest of the 680 pooled same-person and same-relation validation negatives, allowing at most $5\%$ false alarms including ties. We required seed-averaged misses and false alarms each to be at most $10\%$ in each original condition. Round~3 additionally required both limits on binding. All four methods failed even the original criterion (Table~\ref{tab:round3}). The frozen joint head is a separate control from the six-layer tuning in Round~2.

\paragraph{Can a different cutoff suffice?} After scoring, we swept all distinct test scores and the option of rejecting every item. For each seed and condition we minimized the mean of the miss and false-alarm rates, then averaged these minima over seeds. Even this optimistic lower bound exceeds $10\%$ for every method on both same-person and binding pairs. If both seed-averaged errors were at most $10\%$, their mean would also be at most $10\%$. Thus no choice of scalar cutoffs on these scores can meet the target on this sample.

\paragraph{Ranking versus deciding.} On binding pairs the probe gave the told passage a strictly higher score in $92.94\%$ of comparisons, versus $91.39\%$ for the combined score. The paired difference was 1.56 percentage points (exploratory 95\% percentile interval 0.22 to 2.94; 5{,}000 resamples of questions keeping all seeds together). This interval conditions on the sampled topics and fitted heads. Paired ranking compares two passages for the same question. AUROC compares positives and negatives across questions, and a deployed judge sees only one passage. A high paired score therefore need not yield a reliable decision.

The joint and split fingerprints tied on $22.39\%$ and $20.56\%$ of binding pairs, respectively. The archive retains only the maximum agreement. We cannot tell whether an unchanged distractor won on both sides or different facts received equal scores.

\paragraph{Exploratory deferral.} For each seed we chose the highest low cutoff and lowest high cutoff among validation scores that limited misses and false alarms, respectively, to $10\%$ in every validation group. We deferred scores from the low cutoff up to but excluding the high cutoff. On binding, the combined method deferred $28.31\%$ of decisions, missed $7.17\%$ of all positives and accepted $11.22\%$ of all negatives. These denominators include deferred examples. We did not evaluate a verifier or its costs. This analysis leaves the binary criterion unchanged.

\section{Which associations survive restricted access?}

\label{sec:round4}

We asked whether the probe could recognize a participant's association with an activity when it could no longer attend directly to the facts. For example, if participant 343 scored 8 in canoeing and participant 317 scored 5 in snowboarding, the crossed passage exchanges the participants while keeping each score with its activity. The question asks for participant 343's canoeing rating. Each person appears once per passage. The other 18 facts exclude the queried activity and both participants.

\paragraph{Design.} We used frozen Qwen3.5-0.8B-Base with 20 randomized facts, a fixed 144-token gap and a question. The splits contained 3{,}600 training, 1{,}020 validation and 1{,}800 test pairs with disjoint participants and activities across splits. We used six test activities and 600 pairs per condition. The question repeats the activity name. The rating is a single digit, so we can measure unrestricted greedy exact recall and the true digit's log-probability. A uniform digit guess succeeds $10\%$ of the time. The answer space and wording differ from Round~3; the access comparison is within Round~4.

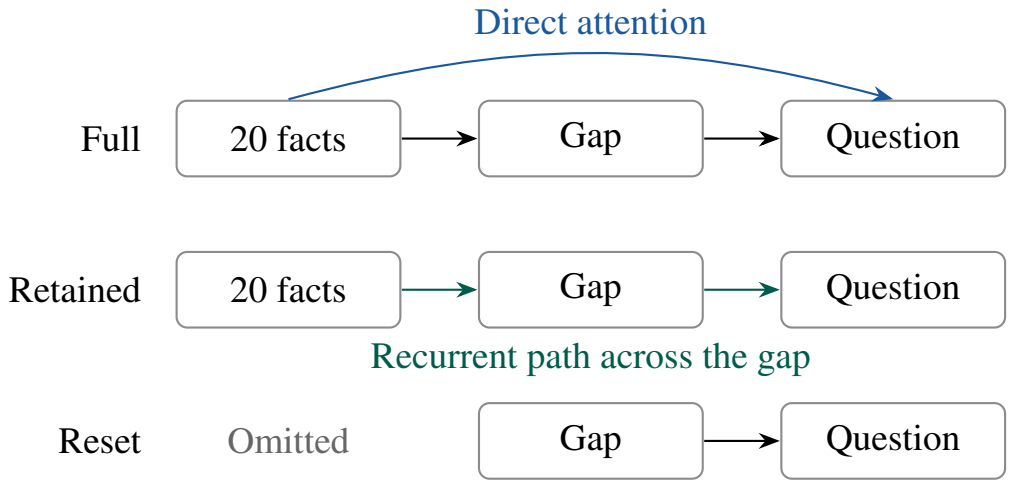
\begin{figure}[t]
\centering
\begin{tikzpicture}[font=\scriptsize,box/.style={draw=black!45,rounded corners=2pt,minimum width=1.48cm,minimum height=5mm},arr/.style={-{Stealth[length=1.4mm]}}]
\foreach \y/\name in {0/Full,-1/Retained,-2/Reset}{
\node[anchor=east] at (-0.85,\y) {\name};
\node[box] at (2,\y) {Gap};
\node[box] at (4,\y) {Question};
}
\node[box] at (0,0) {20 facts};
\node[box] at (0,-1) {20 facts};
\node[text=ink2] at (0,-2) {Omitted};
\draw[arr] (0.75,0)--(1.25,0);
\draw[arr] (2.75,0)--(3.25,0);
\draw[arr,cblue!70!black] (0,0.26) to[bend left=15] node[above]{Direct attention} (4,0.26);
\draw[arr,caqua!50!black] (0.75,-1)--(1.25,-1);
\draw[arr,caqua!50!black] (2.75,-1)--(3.25,-1);
\node[caqua!50!black] at (2,-1.46) {Recurrent path across the gap};
\draw[arr] (2.75,-2)--(3.25,-2);
\end{tikzpicture}
\caption{Access to evidence in Round~4. Full and retained runs use identical input tokens. Reset starts at the gap, so both members of a pair have identical reset input.}
\label{fig:r4access}
\end{figure}

\paragraph{Intervention.} In the retained condition we masked every full-attention layer. Fact tokens kept causal attention within the prefix, gap tokens attended only to themselves, and question tokens attended only within the question. The gap exceeded the summed lookback of the short convolutions. Recurrent layers remained active. The reset control processed only the gap and question under the same restrictions (Figure~\ref{fig:r4access}). This intervention changes attention within the suffix as well as access to the prefix. It does not simulate ordinary passage of time.

\paragraph{Scoring.} We fit separate linear probes on the final prompt state for full and restricted access, using 1{,}000 steps per seed and seeds 0, 1 and 2. Reset uses the retained probe without refitting. The adjusted score subtracts the reset score from the retained score. The two fingerprint methods still index the original facts separately. Combined averages the retained and split scores after training-set standardization. We used the Round~3 validation rule and both $10\%$ limits in each condition.

\begin{table}[t]
\centering\footnotesize\setlength{\tabcolsep}{3pt}
\caption{Round 4. AUROC by near miss (same person, same activity, crossed binding); binding misses and false alarms (FA) in percent at the validation cutoff. Means across three head seeds on the same examples. Reset ties by construction.}
\label{tab:round4}
\begin{tabular}{lrrrrr}
\toprule
 & \multicolumn{3}{c}{AUROC} & \multicolumn{2}{c}{Binding}\\
Method & Person & Activity & Binding & Miss & FA\\
\midrule
Full & 1.0000 & 1.0000 & 0.9990 & 0.00 & 21.50\\
Retained & 0.9997 & 0.6615 & 0.4979 & 88.89 & 11.00\\
Reset & 0.5000 & 0.5000 & 0.5000 & 100.00 & 0.00\\
Adjusted & 0.9994 & 0.6652 & 0.4965 & 73.94 & 26.67\\
Joint & 0.5947 & 0.5404 & 0.5284 & 93.83 & 3.72\\
Split & 0.5329 & 0.5037 & 0.5029 & 99.72 & 0.17\\
Combined & 0.9873 & 0.6176 & 0.4995 & 97.78 & 2.17\\
\bottomrule
\end{tabular}
\end{table}

\paragraph{What the easy conditions permit.} The queried activity appeared only in the positive passage in all 600 same-person pairs. The participant identifier alone likewise solved all 600 same-activity pairs. Both cues tied on all 600 crossed pairs. Thus activity presence suffices to explain near-perfect same-person discrimination; the experiment does not identify the feature the probe used.

\paragraph{Binding and recall.} Full access yielded 597/600 correct ratings on the positive passages, compared with 54/600 under restricted access and 54/600 after reset. True-digit log-probability separated positive from negative passages with AUROC 0.9975, 0.5021 and 0.5000, respectively. The retained probe ranked the positive passage higher in $49.72\%$ of pairs (exploratory 95\% question-bootstrap interval $45.83$--$53.67\%$, 5{,}000 resamples keeping seeds together). Among the 544 pairs with correct full recall and incorrect restricted recall, retained-probe AUROC was 0.4957. This selected subset is descriptive. The experiment did not test the equivalence margins or decoder family needed to bound residual value information. A near-chance linear readout cannot establish that the state contains no binding information.

No method met both limits in all groups (Table~\ref{tab:round4}). Even full access produced $21.50\%$ binding false alarms at the threshold calibrated on the two easier groups. Its high AUROC leaves open whether a cutoff calibrated with binding examples would generalize.

\paragraph{Why the maximum can tie.} On crossed pairs, joint scores tied $50.67\%$ of the time and split scores tied $73.44\%$ of the time. An unchanged fact attained the maximum on both sides in $49.39\%$ and $72.17\%$ of all pairs, respectively, counting co-winners. Shared distractors therefore account for most ties under this scoring rule. This observation does not establish that removing the distractors would yield a usable classifier.

\section{When could recognition save resources?}
\subsection{Membership and value storage}

Fix $n$ distinct addresses. Conditional on these addresses, draw the values independently and uniformly from a set $V$ with $|V|\ge2$. The decoder observes the queried address and a fixed-size memory $M$ without access to the history. Let $h(\delta)$ denote binary entropy in bits.

\begin{proposition}[Cost of recall]
\label{prop:recall}
Suppose that, given any of the $n$ addresses, the value can be recovered from memory $M$ with error probability at most $\delta\le 1-1/|V|$. Then $M$ has at least
\begin{equation}
  n\left(\log_2|V|-h(\delta)-\delta\log_2(|V|-1)\right)\ \text{bits}.
  \label{eq:recall}
\end{equation}
\end{proposition}
\begin{proof}
Condition on the addresses. The size of $M$ in bits is at least $I(v_1,\dots,v_n;M)$. Because the values are independent, this is at least $\sum_i I(v_i;M)=\sum_i\left(\log_2|V|-H(v_i\mid M)\right)$. Fano's inequality gives $H(v_i\mid M)\le h(\delta)+\delta\log_2(|V|-1)$ for each $i$, where monotonicity of the right-hand side on $[0,1-1/|V|]$ covers error rates below $\delta$.
\end{proof}

\begin{proposition}[Cost of recognition \citep{bloom,carter}]
\label{prop:recog}
With independent uniform hashes and an approximately optimal hash count, a Bloom filter recognizes all $n$ stored addresses and falsely recognizes an absent address with probability approximately $\varepsilon$, using about
\begin{equation}
  \frac{n\log_2(1/\varepsilon)}{\ln 2}\approx1.44\,n\log_2(1/\varepsilon)\ \text{bits}.
  \label{eq:recog}
\end{equation}
For a sufficiently large address universe, the approximate membership lower bound is $n\log_2(1/\varepsilon)$ bits to leading order. These guarantees concern exact addresses, with no false negatives or deletions.
\end{proposition}

\begin{corollary}[Awareness zone]
\label{cor:zone}
If a membership filter achieving false-alarm rate at most $\varepsilon$ with no misses fits in fewer bits than the bound in \eqref{eq:recall}, its budget suffices for recognition but cannot guarantee recall error at most $\delta$ for every address. Equation~\eqref{eq:recog} estimates the filter size; close to the boundary one must check the actual integer allocation.
\end{corollary}

\begin{figure}[t]
\centering
\begin{tikzpicture}
\begin{axis}[paperplot,xmode=log,height=5.4cm,xmin=10,xmax=1e7,ymin=0,ymax=22,xlabel={Number of possible values $|V|$},ylabel={Bits per fact},ytick={0,5,10,15,20}]
\addplot[name path=R,domain=10:1e7,samples=60,cblue,line width=1.4pt] {ln(x)/ln(2)-0.469-0.1*ln(x-1)/ln(2)};
\addplot[name path=B,domain=10:1e7,samples=2,corange,line width=1.4pt] {9.585};
\path[name path=T] (axis cs:10,9.585)--(axis cs:1e7,9.585);
\addplot[corange!16] fill between[of=R and B,soft clip={domain=2306:1e7}];
\node[anchor=south east,align=right,font=\scriptsize] at (axis cs:2.2e5,15.4) {recall,\\ $90\%$ correct (lower bound)};
\node[anchor=north east,font=\scriptsize] at (axis cs:9e6,9.3) {recognition, $1\%$ false alarms};
\node[font=\scriptsize\bfseries,align=center] at (axis cs:1.1e6,12.4) {awareness\\ zone};
\end{axis}
\end{tikzpicture}
\caption{Bits needed per fact, from \eqref{eq:recall} with $\delta=0.1$ and \eqref{eq:recog} with $\varepsilon=0.01$. In the shaded zone, a memory can be large enough to recognize every topic and too small to recall every value. These are theoretical curves.}
\label{fig:zone}
\end{figure}
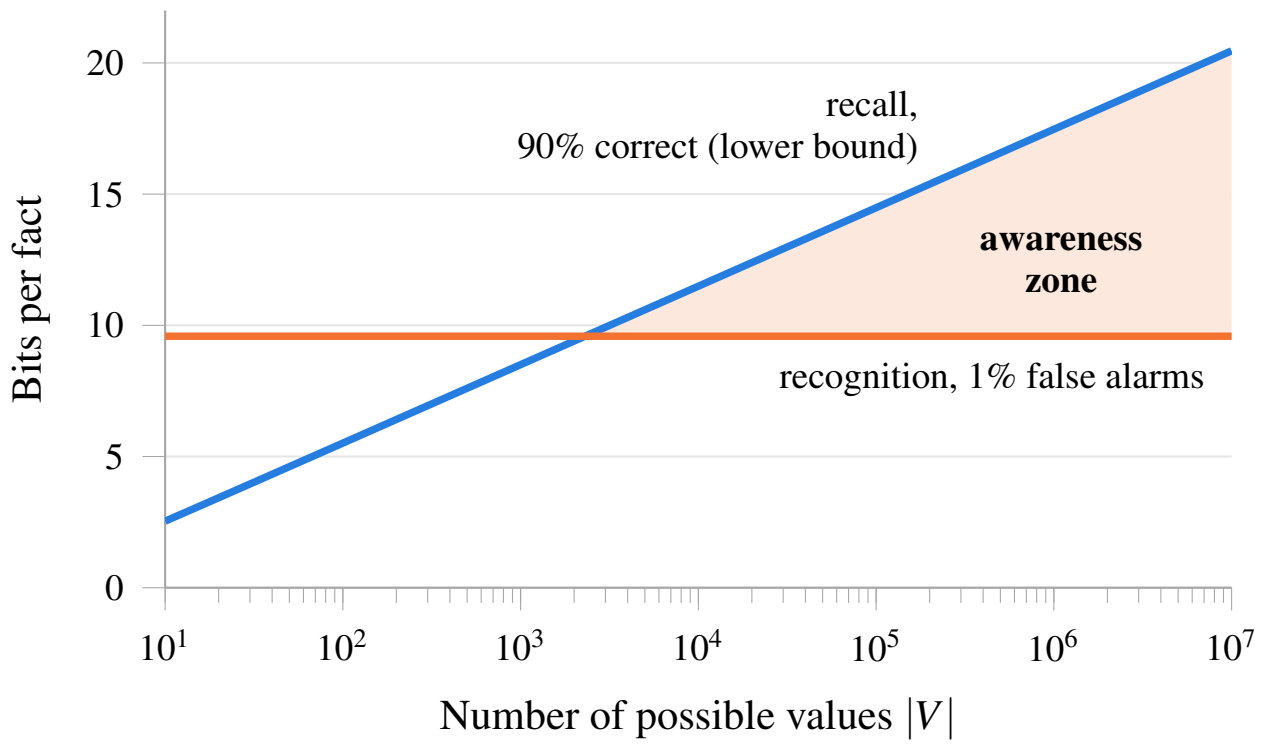

With 100 possible values the Bloom estimate at $5\%$ false alarms is 6.24 bits per fact, above the recall lower bound of 5.51. This comparison leaves the cheaper task undecided. At $1\%$ false alarms and $90\%$ recall accuracy, the recall lower bound first exceeds the Bloom estimate at $|V|=2{,}306$ (Figure~\ref{fig:zone}). This crossover describes the idealized curves only.

\paragraph{What the index costs.} Each proposed index entry uses 256 fingerprint bits and a 64-bit position, about 33 times the ideal Bloom estimate at $1\%$ false alarms. The extra bits support approximate matching and location; the filter only tests membership. The comparison does not give the two systems equal error rates. For short values the 320-bit index lies outside the illustrated zone. A useful baseline would store short values alongside their fingerprints. The entry size is independent of value length, but \akili{} also keeps the full history. Its practical case therefore depends on the cost of selective lookup and the reliability of learned addresses (Section~\ref{sec:address}).

\subsection{When the distinction lowers cost}

Let a context-dependent question be in state \rem, \fgt{} or \nev{} with probabilities $\pi_R$, $\pi_F$, $\pi_N$. Looking back costs $c$ and then yields the correct response. Wrongly stating that something was not given costs $u>c$. To isolate the role of recognition, suppose the model knows reliably when it can recall. A \emph{two-way} policy answers when it can and looks back otherwise. A \emph{three-way} policy looks back only if the address is recognized, where recognition has false-alarm rate $\varepsilon$ and miss rate $\gamma$.

\begin{proposition}[Value of recognition]
\label{prop:value}
The expected cost of the two-way policy exceeds that of the three-way policy by
\begin{equation}
  \Delta=\underbrace{\pi_N(1-\varepsilon)\,c}_{\text{searches avoided}}-\underbrace{\pi_F\,\gamma\,(u-c)}_{\text{harm from misses}} .
  \label{eq:value}
\end{equation}
\end{proposition}
\begin{proof}
The policies act identically on \rem{} questions. On \nev{} questions the two-way policy always pays $c$, and the three-way policy pays $c$ only on a false alarm, saving $(1-\varepsilon)c$. On \fgt{} questions the two-way policy pays $c$, and the three-way policy pays $(1-\gamma)c+\gamma u$, an increase of $\gamma(u-c)$.
\end{proof}

For $c>0$ and $\varepsilon<1$, recognition saves cost precisely when
\begin{equation}
 \pi_N > \pi_N^\star =
 \frac{\pi_F\gamma(u/c-1)}{1-\varepsilon}.
 \label{eq:break-even}
\end{equation}
Since $\pi_N\leq 1-\pi_F$, some operating points can never save cost at a fixed $\pi_F$. When $u>2c$, each miss costs more than an unnecessary search. The best threshold still depends on the relative frequencies of the two errors.

\paragraph{Imperfect retrieval and overhead.}
Let $b$ be the extra cost of recognition per question, including amortized index writes and reads. For policy $j\in\{2,3\}$ and state $s\in\{F,N\}$, define $L_{js}=c_{js}+q_{js}w_{js}$ conditional on a lookup. Here $c_{js}$ is mean search cost, $q_{js}$ the probability of a wrong response after lookup, and $w_{js}$ its mean penalty given an error. All costs use the same units. Keeping the assumption of reliable recall detection, the net saving is
\begin{equation}
\begin{aligned}
 \Delta_{\rm net}={}&\pi_N(L_{2N}-\varepsilon L_{3N})-b\\
 &+\pi_F[L_{2F}-(1-\gamma)L_{3F}-\gamma u].
\end{aligned}
\label{eq:net-saving}
\end{equation}
Setting all $L_{js}=c$ and $b=0$ recovers \eqref{eq:value}. A cheaper targeted search can help; retrieving a wrong passage can erase that gain. Evaluating the integrated judge will also require measuring errors in its recall decisions.

\paragraph{When would the measured rates pay off?}
The address test measures misses on supplied facts. The cost model needs misses conditional on failed recall. We use the former as a proxy and vary the type of absent fact in Table~\ref{tab:cost-projection}. We have yet to measure these conditional rates, the frequency of each question type or the integrated judge's costs in conversations.

\begin{table}[htbp]
\centering\footnotesize
\caption{Projected break-even share of never-told questions, with $\pi_F=0.30$, $u=10c$, perfect lookup and zero overhead. The first row is illustrative. The others use paired round 2 test rates at thresholds chosen on validation data, averaged over three seeds. We compute $\pi_N^\star$ from unrounded rates.}
\label{tab:cost-projection}
\setlength{\tabcolsep}{4pt}
\begin{tabular}{lrrr}
\toprule
Scenario & Miss $\gamma$ & False alarm $\varepsilon$ & $\pi_N^\star$ \\
\midrule
Illustrative & 19.00\% & 1.00\% & 51.82\% \\
\midrule
Unrelated & 18.56\% & 0.03\% & 50.13\% \\
Same topic & 19.04\% & 0.12\% & 51.47\% \\
Same person & 19.42\% & 17.82\% & 63.81\% \\
\bottomrule
\end{tabular}
\end{table}

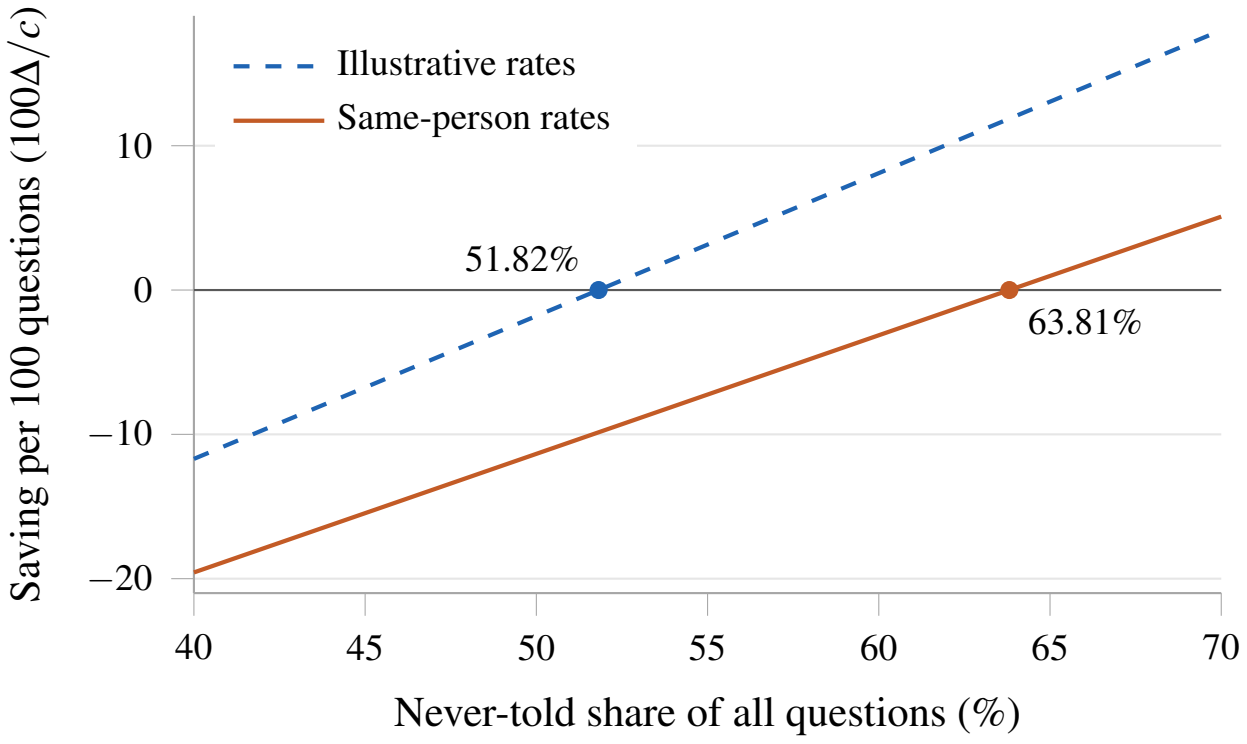
\begin{figure}[htbp]
\centering
\begin{tikzpicture}
\begin{axis}[paperplot,width=.97\columnwidth,height=5.4cm,
 xmin=40,xmax=70,ymin=-21,ymax=19,
 xtick={40,45,50,55,60,65,70},ytick={-20,-10,0,10},
 xlabel={Never-told share of all questions (\%)},
 ylabel={Saving per 100 questions ($100\Delta/c$)},
 legend style={at={(0.02,.98)},anchor=north west,draw=none,
 font=\scriptsize,fill=white,cells={anchor=west}}]
\addplot[black!65,thin,forget plot] coordinates {(40,0) (70,0)};
\addplot[cblue!80!black,thick,dashed,domain=40:70,samples=2] {.99*x-51.3};
\addlegendentry{Illustrative rates}
\addplot[corange!80!black,thick,domain=40:70,samples=2] {.821777778*x-52.44};
\addlegendentry{Same-person rates}
\fill[cblue!80!black] (axis cs:51.81818,0) circle[radius=1.7pt];
\fill[corange!80!black] (axis cs:63.81287,0) circle[radius=1.7pt];
\node[font=\scriptsize,anchor=south east] at (axis cs:51.81818,0) {51.82\%};
\node[font=\scriptsize,anchor=north west] at (axis cs:63.81287,0) {63.81\%};
\end{axis}
\end{tikzpicture}
\caption{Projected saving relative to looking back whenever recall fails, under Table~\ref{tab:cost-projection}'s assumptions. Below zero, false denials cost more than the searches avoided. The horizontal axis shows the range around the two break-even points.}
\label{fig:cost-projection}
\end{figure}

For same-person near misses, \eqref{eq:value} gives $\Delta/c\approx0.82178\pi_N-0.5244$. With 30 forgotten, 60 never-told and 10 remembered questions per 100, the two-way policy costs $90c$ and the three-way policy costs $93.13c$, including the penalty for false denials. Even at the largest feasible $\pi_N=0.70$, the projected saving is only $5.08c$ per 100 questions (Figure~\ref{fig:cost-projection}). These are expected costs, not measured runtime savings.

\paragraph{A target for the next experiment.}
With perfect lookup, $\pi_F>0$ and overhead $b$, positive savings require
\[
 \gamma < \frac{\pi_N(1-\varepsilon)-b/c}{\pi_F(u/c-1)} .
\]
At $\pi_N=0.60$ and the same-person false-alarm rate above, the miss ceiling is $18.26\%$ with no overhead and $17.52\%$ if $b=0.02c$ per question. These point estimates ignore sampling uncertainty. A new threshold changes both rates, so we would select it on validation data and estimate net savings jointly on fresh test conversations. In the separate test-set sweep in Table~\ref{tab:round2}, limiting false alarms to $5\%$ gave $49.5\%$ misses for the same person. Even zero false alarms could not offset those misses at $\pi_F=0.30$ and $u=10c$.

\section{Limitations and risks}
\label{sec:limits}

\paragraph{Scope of the evidence.} We tested two existing models on synthetic English text. The four rounds used different training regimes and tasks. Round~4 uses six held-out activities, one question template and a fixed gap. The three seeds change the fitted heads, not the examples. Neither natural conversational forgetting nor the proposed architecture's end-to-end cost has been established.

\paragraph{Updates and contradictions.} A question may match several past statements, including an obsolete answer. Recording a position lets a retrieval system check later corrections. An index alone cannot determine which statement applies, especially when the context overrides the model's prior knowledge. Our tests do not measure how often the model would return an outdated answer.

\paragraph{Deletion and privacy.} A fingerprint and its position can expose which topics a user discussed. The index needs the same protections as the conversation. Deleting one entry may leave traces in the recurrent state and cached representations of later tokens. Removing those traces may require recomputing the affected states.

\paragraph{Harm from false denials.} A model that says ``you never told me that'' when it was told may mislead or frustrate people, and in medical or legal settings the consequences could be serious. A deployed system would need to measure such errors separately. In sensitive uses, looking back before any denial is the safer policy.

\section{Conclusion}

A model that cannot answer may benefit from retrieving earlier evidence. The benefit depends on whether the evidence exists, how accurately the model can recognize prior exposure and what a failed lookup or a false denial costs. These conditions motivate the proposed \akili{} architecture.

In both models, a linear probe could tell whether a fact had appeared after the model failed to repeat its value exactly. In Qwen the probe weakened from 0.94 AUROC at 500 tokens to 0.80 at 2{,}000. At the latter distance, Qwen still gave the correct answer a higher score in the told context in $59.4\%$ of matched pairs, despite a pooled AUROC of 0.505 for that score. In Mamba-370M the probe scored 0.956 at 8{,}000 tokens, where exact recall was only $1\%$ and the true answer's log-probability scored 0.952. We therefore cannot say whether the probe detects recognition independently of information about the answer.

In Round~2, even uncompressed addresses missed the same-person target. In Round~3 a full-context probe ranked the correct passage higher in $92.94\%$ of crossed pairs, yet no scalar cutoff on its scores met both error limits. Round~4 showed how much the control matters: with direct attention blocked, the probe scored 0.9997 when activity presence sufficed and 0.4979 when both activities and participants were preserved. This extends earlier findings on familiar components and their recombinations \citep{afendulev26}. Whether a compact record of the association itself can guide retrieval economically under paraphrase remains open. \akili{} has not been trained.

{\footnotesize\setlength{\bibsep}{2.5pt}
\bibliographystyle{unsrtnat}
\bibliography{references}}

\end{document}